\documentclass[letterpaper, 10pt, journal, twoside]{IEEEtran}
\usepackage{anyfontsize}
\usepackage[utf8]{inputenc}
\usepackage[T1]{fontenc}
\usepackage{amsmath, amssymb, graphicx, booktabs, bbm, stfloats}
\usepackage{cite}
\usepackage{algorithm}
\usepackage{algpseudocode}
\usepackage{float}
\usepackage{placeins}
\usepackage[hidelinks]{hyperref}
\usepackage{color}
\usepackage[caption=false,font=footnotesize]{subfig}
\usepackage{import}
\graphicspath{{manuscript_src/}}
  \AtBeginDocument{%
    \setlength{\floatsep}{0.50\baselineskip}%
    \setlength{\textfloatsep}{1.00\baselineskip}%
    \setlength{\dblfloatsep}{0.50\baselineskip}%
    \setlength{\dbltextfloatsep}{1.00\baselineskip}%
    \setlength{\intextsep}{0.50\baselineskip}%
    \setlength{\abovecaptionskip}{0.25\baselineskip}%
  }

\begin{document}

  \title{C$^3$-LoRM: Unified Multi-Skill Locomotion Control for Wheel-Legged Robots via Contrastive Command-Conditioned Low-Rank Modulation}

\author{Xing He$^{1}$, Jiatao Ding$^{2}$ and~Liang~Hu$^{1}$
\thanks{$^{1}$ X. He and L.~Hu are with the School of Intelligence Science and Engineering, Harbin Institute of Technology, Shenzhen,
China. $^{2}$ J. Ding is with Beijing Zhongguancun Academy and Zhongguancun Institute of Artificial Intelligence, Beijing, China.}}
\maketitle

\begin{abstract}
Achieving unified multi-skill locomotion for a wheel-legged robot via a single policy is challenging because wheel rolling, bipedal walking, jumping, base-height regulation, and terrain traversal involve distinct contact patterns and conflicting objectives. We propose Contrastive Command-Conditioned Low-Rank Modulation (C$^3$-LoRM), a parameter-efficient architecture that represents skill-specific behaviors as command-conditioned low-rank residuals of a shared locomotion backbone. Unlike Mixture-of-Experts policies, C$^3$-LoRM jointly learns the shared backbone and command-modulated low-rank subspaces within a unified controller. A Barlow Twins regularizer aligns skill commands with their induced modulation parameters to reduce interference and improve skill separability. Simulation experiments demonstrate that C$^3$-LoRM achieves stronger overall multi-skill and terrain-traversal performance with fewer trainable parameters than the MoE baseline. Zero-shot deployment on TRON-1 demonstrates gait transitions, mixed-terrain traversal, stair ascent, fall recovery, and high-speed in-place spinning at $20\,\mathrm{rad/s}$.

\textit{Note to Practitioners}----Wheel-legged robots are promising platforms for automated inspection and transportation in environments containing uneven surfaces, stairs, and obstacles. These applications require multiple locomotion skills and smooth transitions between them while maintaining balance. Developing separate controllers for individual skills increases implementation complexity and makes skill transitions difficult to manage. This article presents a unified control framework that integrates multiple locomotion skills into a single policy through command-conditioned low-rank modulation and contrastive regularization. Experiments on a physical wheel-legged robot demonstrate wheeled locomotion, bipedal walking, jumping, base-height regulation, uneven-terrain traversal, fall recovery, and high-speed spinning. The controller also supports transitions between locomotion modes without explicit transition training. The proposed framework offers a compact alternative to multiple specialized controllers for robotic automation systems.

\end{abstract}

\section{INTRODUCTION}

Wheel-legged robots combine the energy efficiency of wheels with the terrain adaptability of legs. This hybrid design enables diverse locomotion skills, including high-speed wheel rolling, bipedal walking, dynamic jumping, and base height regulation, allowing the robot to adapt to a wide range of unstructured environments. Traditional model-based frameworks \cite{8793792, 9561579, 10288547, 10597662, 10801943} provide stable controllers for specific locomotion skills but require precise dynamic models and hand-tuned state machines, making smooth multi-mode transitions on complex terrains challenging. Although these locomotion skills differ substantially in contact patterns and actuation requirements: rolling emphasizes continuous wheel-ground interaction, bipedal walking requires intermittent contact coordination, jumping and stair traversal demand aggressive force generation and precise body stabilization, they still share common control primitives, such as maintaining body balance, tracking commanded velocity, regulating base posture, and recovering from disturbances. How to exploit the shared structure while preserving skill-specific adaptability remains a central challenge for unified wheel-legged locomotion.

\begin{figure}[htbp]
    \centering
    % \vspace{-0.2cm} 
    \begin{minipage}[b]{0.64\linewidth}
        \centering
        \subfloat[Continuous base-height regulation]{
            \includegraphics[height=3.6cm]{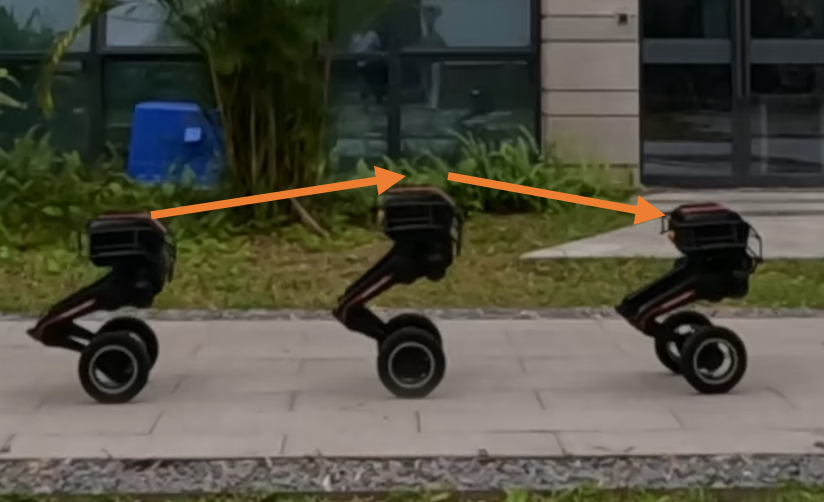}
            \label{fig:sub_a}
        }
        \vspace{-0.3cm} 
    \end{minipage}%
    \hfill
    \begin{minipage}[b]{0.34\linewidth}
        \centering
        \subfloat[Stair ascent]{
            \includegraphics[height=3.6cm]{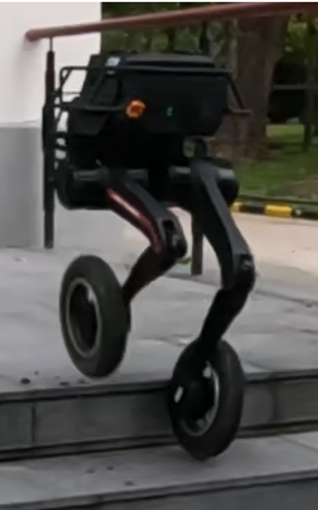}
            \label{fig:sub_b}
        }
        \vspace{-0.3cm} 
    \end{minipage}
    \vspace{-0.1cm} 
    \subfloat[Transitions: rolling, stepping, and jumping.]{
        \includegraphics[width=0.98\linewidth]{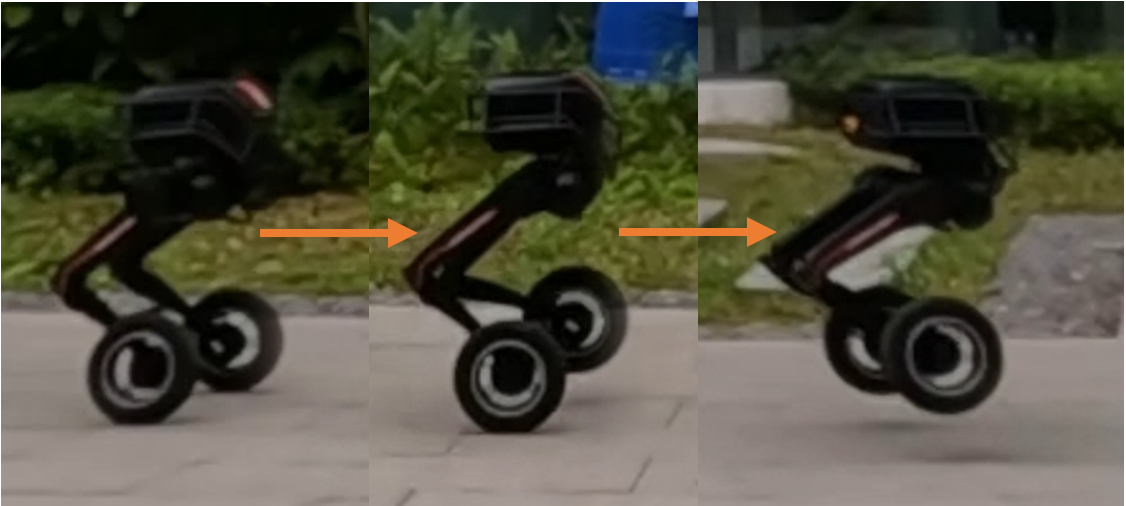}
        \label{fig:sub_c}
    }
    \caption{Real-world deployment of the proposed C$^3$-LoRM policy on the TRON-1 wheel-legged robot.}
    \label{fig:main_three_figs}
\end{figure}

Deep Reinforcement Learning (DRL) has become a powerful tool for locomotion control because it can learn feedback policies without explicit dynamics modeling. However, learning a single policy for multiple wheel-legged skills introduces multi-task interference. For example, wheel rolling favors continuous ground contact and smooth velocity tracking, whereas bipedal walking and jumping require intermittent contacts, forceful leg motions, and precise body stabilization. When these behaviors are trained jointly with a fully shared network, their gradients may interfere with each other, leading to negative transfer and unstable transitions \cite{ms:yu2020gradient, ms:yang2020multi, wang2025from}. To mitigate these issues, some research leverages Adversarial Motion Priors (AMP) \cite{vollenweider2023advanced} or generative diffusion models \cite{yang2025multi}, but they typically rely on high-quality reference trajectories or incur prohibitive real-time inference overhead, limiting their deployment in high-frequency control. Among reference-free methods, Mixture-of-Experts (MoE) architectures alleviate this issue by assigning different behaviors to different expert subnetworks, but introduce parameter redundancy since different skills still share a large portion of the same stabilization and tracking mechanism \cite{zhang2024deep}, \cite{he2026adaptive}. 

In this article, we propose Contrastive Command-Conditioned Low-Rank Modulation (C$^3$-LoRM), an end-to-end framework that combines a shared locomotion backbone with command-conditioned low-rank residual branches inspired by Low-rank Adaptation (LoRA) \cite{DBLP:conf/iclr/HuSWALWWC22}. The shared backbone captures common control primitives such as balance and velocity regulation, whereas the residual branches model gait- and contact-dependent variations. Within this framework, a skill encoder maps each command to a compact representation that modulates these branches. This design enables skill specialization within low-rank subspaces while retaining a unified policy across locomotion modes.
 
To improve the consistency between skill commands and the induced policy adaptations, we introduce a Barlow Twins regularization term \cite{pmlr-v139-zbontar21a} between the command embedding and the corresponding modulation parameters. It encourages different skills to induce more discriminative modulation patterns, thereby reducing representation overlap and improving transition stability.

The main contributions are summarized as follows:
\begin{itemize}
    \item We formulate unified multi-skill wheel-legged locomotion as a shared stabilizing policy with command-conditioned low-rank skill adaptations, exploiting the common balance structure among rolling, bipedal walking, jumping, height regulation, and terrain traversal.
    \item We propose C$^3$-LoRM, a jointly trained, LoRA-inspired policy architecture that modulates low-rank residual branches using skill commands, enabling skill-specific policy deformation without pretrained weights or multiple expert subnetworks.
    \item We incorporate contrastive learning that distinguishes task commands in a latent space, encouraging more separable skill representations and reducing interference during joint multi-skill training.
\item We validate our approach through extensive simulation and real-world experiments, demonstrating improved overall performance in multi-terrain traversal, gait switching, base-height regulation, and real-world stair ascent compared with representative baselines.
\end{itemize}

\section{RELATED WORK}
\subsection{Learning-based Legged and Wheel-Legged Locomotion}

Deep Reinforcement Learning (DRL) has become a powerful tool for robotic locomotion, enabling feedback policies that are difficult to design manually for high-dimensional and contact-rich systems. Supported by massively parallel simulations \cite{rudin2022learning, makoviychuk2021isaac}, various frameworks encompassing latent terrain encoding \cite{nahrendra2023dreamwaq, DBLP:conf/rss/KumarFPM21}, privileged teacher-student distillation \cite{miki2022learning, wang2024cts}, and sim-to-real dynamic modeling \cite{himloco, hl:radosavovic2024real} have achieved robust legged locomotion on challenging terrains. 
Recent progress further extends learned locomotion to agile maneuvers such as dynamic jumping \cite{buriani2026symbolic, panichi2025fly} and extreme perceptive parkour \cite{cheng2024extreme, zhuang2023robot, zhu2026hiking}. 

Compared with purely legged robots, wheel-legged robots introduce additional challenges due to the hybrid dynamics of continuous rolling and discrete stepping. Existing learning-based methods for wheel-legged robots have therefore often focused on specific capabilities. For example, multi-agent reinforcement learning has been utilized for precise trajectory tracking \cite{marl_tracking}, and predictive energy-aware gait selection frameworks have been developed for agile omnidirectional movement \cite{atros, energy_omni}. For navigating unstructured physical environments, recent works have proposed tailored strategies, such as blind stair climbing \cite{stair_climbing}, and active height adjustment on rugged terrains \cite{terrain_height}. Furthermore, self-adaptive control strategies have been developed to maintain deployment robustness under limited exteroception \cite{self_adaptive}. Although these methods demonstrate strong performance in their respective settings, they typically target a specific gait, terrain type, or adaptation mechanism. How to integrate these skills into a single, unified framework remains insufficiently explored.

\subsection{Multi-Task Learning for Locomotion Control}
Recent locomotion studies have explored unified policy learning through bio-inspired architectures \cite{yang2025bio}, gait-conditioned reward shaping \cite{atanassov2024curriculum}, diffusion-based motion generation \cite{fan2025one, yang2025multi}, and expert distillation \cite{wang2025from, wang2025msd, switching_motion_control, vollenweider2023advanced}. Mixture-of-experts (MoE) architectures address multi-skill interference by routing different behaviors through specialized subnetworks \cite{Jacobs_Jordan_Nowlan_Hinton_1991, shazeer2017, 11246585, wang2025more, celik2024acquiring, he2026adaptive}. Although specialization can improve task capacity, maintaining multiple experts increases the model size and may introduce discontinuities when the routing weights change. Compact and continuously conditioned specialization is therefore attractive for high-frequency wheel-legged control.

 Low-rank adaptation provides a compact mechanism for specializing network behavior and has recently been introduced into reinforcement learning and locomotion \cite{daneshmand2026slowrl}. We extend this principle to dynamic command conditioning: instead of storing a separate update for each skill, the command representation continuously modulates the low-rank residual branches of the policy. Contrastive representation learning has also been used in locomotion for representation alignment \cite{mousa2025tar}, terrain-transition modeling \cite{he2025residual}, fault-tolerant control \cite{fu2025contrastive}, and latent-dynamics embedding \cite{himloco, zeng2026cmr}. In C$^3$-LoRM, it regularizes the correspondence between a skill command and the structural modulation induced inside the policy, complementing the compact low-rank architecture.

Versatile Skill Control (VSC) \cite{li2023vsc} learns separable latent skills by adversarially imitating an unlabeled mixture of reference motions. C$^3$-LoRM instead associates explicit task commands with the low-rank modulation induced by reinforcement learning, without requiring reference motion trajectories. InfoNCE \cite{oord2018cpc} and DIAYN \cite{eysenbach2019diayn} provide two related representation objectives: the former contrasts paired representations against batch negatives, whereas the latter encourages skills to visit distinguishable states. To compare these representation-learning mechanisms, we implement InfoNCE- and DIAYN-based variants using the same policy architecture and training setting, and evaluate them against the Barlow Twins objective adopted in C$^3$-LoRM.

 \section{SYSTEM OVERVIEW \& PROBLEM FORMULATION}
\label{sec:overview}

\begin{figure*}[t]
\centering
\includegraphics[width=\textwidth]{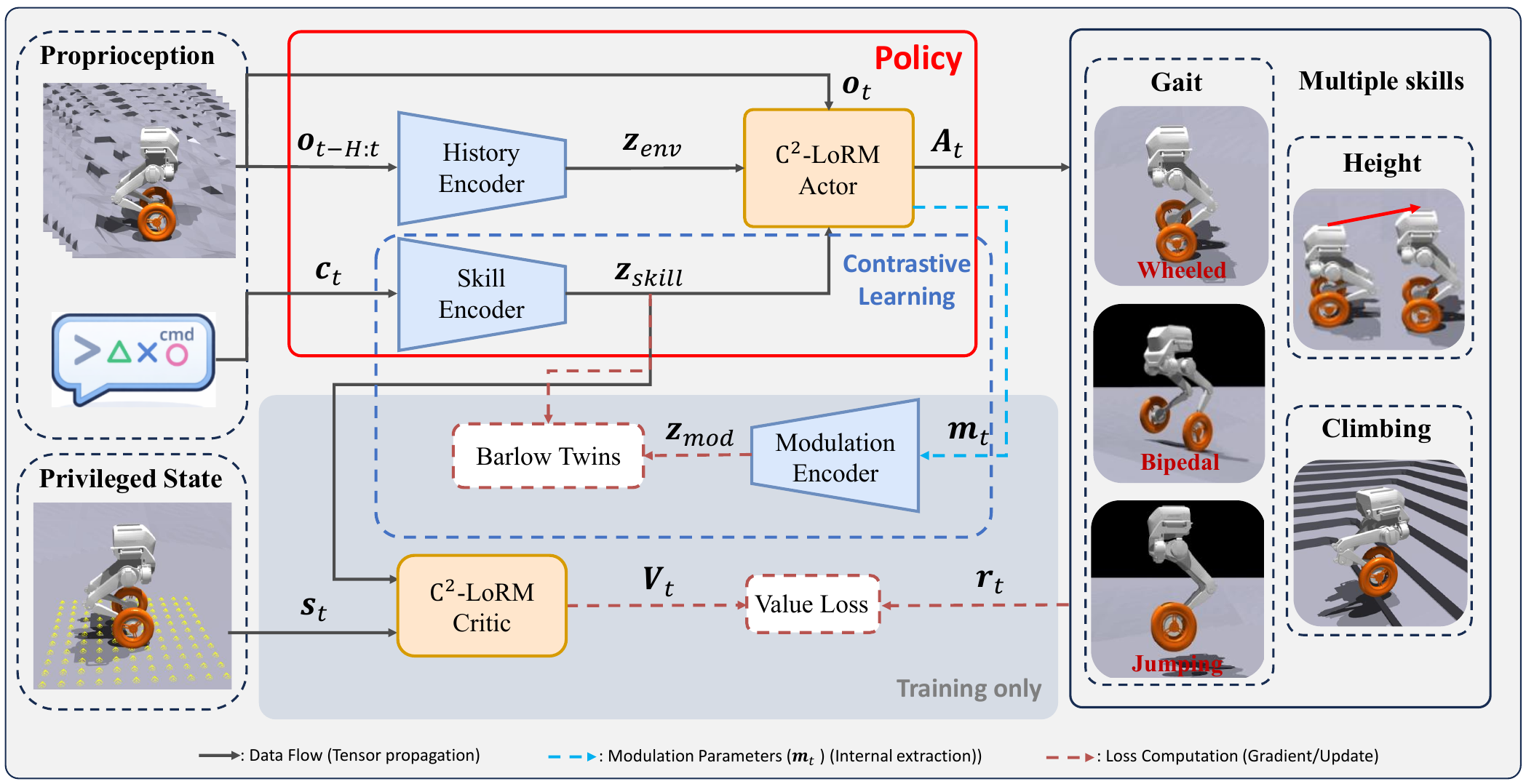}
    \vspace{-4mm}
\caption{Overview of the C$^3$-LoRM framework. The online policy uses proprioceptive history and skill commands to generate actions through a shared C$^2$-LoRM actor. The history encoder extracts an implicit environment representation, while the skill encoder produces a command embedding that modulates the low-rank residual branches of the actor. During training, an asymmetric critic uses privileged simulation states for PPO updates. A contrastive branch further aligns the skill embedding with the command-induced modulation parameters to reduce multi-skill interference. The critic and contrastive branch are used only during training and are not required for deployment.}\label{fig:pipeline}
\end{figure*}

We consider the problem of learning a single policy for multi-skill locomotion of a balancing wheel-legged robot. The policy is required to execute heterogeneous skills, including wheel rolling, bipedal walking, jumping, base-height regulation, and terrain traversal, according to user-specified skill commands. These skills share common balancing requirements but differ in contact patterns and actuation priorities. Therefore, the goal is to learn a command-conditioned policy that preserves a shared stabilizing structure while adapting its behavior to different locomotion modes.

\subsection{System Framework}
The framework is built upon two key components: a command-conditioned low-rank policy architecture, termed C$^2$-LoRM, and a contrastive regularization applied to the command-induced modulation parameters. C$^2$-LoRM follows the low-rank parameterization of LoRA but it is trained end-to-end rather than used for fine-tuning. In particular, with C$^2$-LoRM, the shared backbone, encoders, and low-rank factors are jointly optimized from random initialization. As illustrated in Fig.~\ref{fig:pipeline}, the online policy takes two inputs: the proprioceptive observation history $o_{t-H:t}$ and the current skill command $c_t$. 
The history encoder maps $o_{t-H:t}$ into a compact latent representation $z_{\mathrm{env}}$, which captures the recent robot-environment interaction and implicit dynamics, following the Hybrid Internal Model (HIM) formulation~\cite{himloco}. 
In parallel, the skill encoder maps the command $c_t$ into a skill embedding $z_{\mathrm{skill}}$, which specifies the desired locomotion mode, such as wheel rolling, bipedal stepping, jumping, or base-height regulation. 
The C$^2$-LoRM actor then uses $z_{\mathrm{skill}}$ to modulate its low-rank residual branches while keeping the main policy backbone shared across all skills. 
Given the current observation and the two latent representations, the actor outputs the action $a_t$, including leg-joint position targets and wheel-velocity commands, which are tracked by the low-level controller.

During training, we adopt an asymmetric actor-critic scheme. 
The actor only receives deployable proprioceptive observations and skill commands, whereas the critic additionally uses privileged simulation states $s_t$, such as terrain and contact information, to provide more accurate value estimates. 
Policy optimization is performed with PPO using the collected rewards $r_t$, actions $a_t$, and value estimates $V_t$ over diverse locomotion tasks. 
This design enables the actor to learn a deployable feedback policy while benefiting from privileged information during training.

At deployment, the critic, modulation encoder, and contrastive loss branch are removed, and the robot executes the policy using only the history encoder, skill encoder, and C$^2$-LoRM actor.

\subsection{Command-Conditioned RL Formulation}
\label{sec:rl_formulation}

We model the multi-skill wheel-legged locomotion task as a Markov Decision Process (MDP) defined by the tuple $\mathcal{M} = (\mathcal{S}, \mathcal{O}, \mathcal{A}, \mathcal{C}, \mathcal{P}, \mathcal{R}, \gamma)$. Here, $\mathcal{S}$, $\mathcal{O}$ and $\mathcal{C}$ represent the state, observation and command spaces, respectively, $\mathcal{A}$ denotes the action space, $\mathcal{P}: \mathcal{S} \times \mathcal{A} \times \mathcal{C} \rightarrow \mathcal{P}(\mathcal{S})$ characterizes the stochastic state transition, $\mathcal{R}: \mathcal{S} \times \mathcal{A} \times \mathcal{C} \rightarrow \mathbb{R}$ is the reward function, and $\gamma \in [0, 1)$ is the discount factor. We use an asymmetric actor-critic framework. The actor network receives only observations and commands available on the real robot, and outputs the action $a_t \sim \pi_\theta(a_t \mid o_{t-H:t}, c_t)$. During training, the critic network has access to privileged simulation states $s_t \in \mathcal{S}$, such as base linear velocity, contact forces, and local terrain information. 
The critic is therefore defined as $V_\phi(s_t, c_t)$ and is used only to stabilize policy optimization in simulation. 

\textbf{State Space $\mathcal{S}$:} The privileged state information available exclusively in simulation, including base linear velocity, contact forces, and local terrain height maps. 

\textbf{Observation Space $\mathcal{O}$:} The observation space $\mathcal{O}$ comprises a temporal history of proprioceptive sensory data, including base orientation, angular velocity, joint states (positions and velocities), and previous actions. By processing the history sequence $o_{t-H:t}$, the policy implicitly infers environmental properties and the robot's internal dynamics.

\textbf{Action Space $\mathcal{A}$:} The action space $\mathcal{A}$ consists of target positions for the 6 leg joints and velocity commands for the 2 actuated wheels. These output actions are executed via a low-level PD controller to generate motor torques at 500 Hz.

\textbf{Command Space $\mathcal{C}$:} The command space $\mathcal{C}$ consists of 4 different commands: wheeled rolling, bipedal walking, jumping, and base-height regulation. We use $\delta_{w},\delta_{b},\delta_{j},\delta_{h}\in\{0,1\}$ to activate the corresponding reward branch. Terrain traversal is not assigned a separate command label. Instead, it is realized under the locomotion commands across different terrain conditions%To examine whether the proposed framework accommodates other skill learning, the command interface is extended with two mode indicators for fall recovery/self-righting and high-speed in-place spinning at $20\,\mathrm{rad/s}$. %These additional skills use the same proprioceptive policy interface, and they are evaluated only with the C$^3$-LoRM policy, rather than included in the baseline comparison
.

\textbf{Reward Function $\mathcal{R}$:} Learning diverse motor skills requires a composite reward structure that balances tracking performance with physical constraints. To reduce gradient interference caused by conflicting objectives in multi-task learning, we implement a reward routing mechanism. This mechanism utilizes mode indicator variables to dynamically activate skill-specific reward terms. The total reward function $r_{total}$ is formulated as
\begin{equation}
\begin{split}
r_{total} = & r_{share} + \delta_{h}r_{height} + \delta_{w}r_{wheel} \\
& + \delta_{b}r_{biped} + \delta_{j}r_{jump},
\end{split}
\end{equation}
where $r_{share}$ represents the shared stability baseline. Detailed formulations for rewards are provided in Appendix A.

\textbf{Objective Function:} The goal is to learn an optimal policy $\pi^*$ that maximizes the expected discounted return over a trajectory $\tau$:
\begin{equation}
J(\pi) = \mathbb{E}_{\tau \sim \pi} \left[ \sum_{t=0}^{T} \gamma^t r_t \right],
\end{equation}
where $r_t$ is the step reward derived from the multi-objective reward function $\mathcal{R}$.

\textbf{Termination Conditions:} An episode terminates ($d_t = 1$) if the robot overturns, encounters unsafe body contact, or reaches the maximum episode length. Overturning is defined by the gravity projection on the body-frame $z$-axis ($g_{body,z} > 0$), and unsafe contact is triggered when non-designated links (e.g., the base) collide with the environment beyond a predefined force threshold.

\subsection{Training Objective}

The policy is optimized with Proximal Policy Optimization (PPO) \cite{schulman2017proximal}. 
Using a minimization form, the PPO loss is written as
\begin{equation}
\mathcal{L}_{PPO} = \mathcal{L}_{\pi} + c_1 \mathcal{L}_{v} - c_2 \mathcal{H}(\pi),
\label{eq:ppo_loss}
\end{equation}
where $\mathcal{L}_{\pi}$, $\mathcal{L}_{v}$, and $\mathcal{H}(\pi)$ separately denote the clipped surrogate objective, value function regression error and entropy bonus, with $c_1$ and $c_2$ serving as weighting coefficients for the value and entropy terms, respectively. 

In addition to the PPO objective, C$^3$-LoRM introduces a contrastive regularization loss on the command-induced modulation parameters. 
For each command $c_t$, the actor generates a set of internal low-rank modulation parameters, which are concatenated as
\begin{equation}
    m_t = [\alpha_t^{(1)}, \beta_t^{(1)}, \ldots, 
    \alpha_t^{(L)}, \beta_t^{(L)}],
\end{equation}
where $L$ is the number of modulated layers. 
A modulation encoder projects $m_t$ into $z_{\mathrm{mod}}$, and a Barlow Twins loss $\mathcal{L}_{\mathrm{BT}}$ is applied between $z_{\mathrm{skill}}$ and $z_{\mathrm{mod}}$. 
This regularization encourages the skill command and the induced policy adaptation to be consistent, reducing representation overlap among heterogeneous skills.

The overall training objective is
\begin{equation}
    \mathcal{L}
    =
    \mathcal{L}_{\mathrm{PPO}}
    +
    \lambda_{\mathrm{BT}} \mathcal{L}_{\mathrm{BT}},
\label{eq:total_loss}
\end{equation}
where $\lambda_{\mathrm{BT}}$ controls the strength of the contrastive regularization.

Notably, unlike conventional observation-level contrastive methods, $\mathcal{L}_{BT}$ operates directly on the internal modulation parameters $m_t$ within the C$^2$-LoRM subspaces. This mechanism ensures that the learned representation not only achieves agile locomotion but also retains a specialized, disentangled parameter space for each gait, effectively mitigating the negative transfer typical of joint multi-task training.

\section{The C$^3$-LoRM Methodology}
\label{sec:method}
This section presents the proposed C$^3$-LoRM method. We first introduce the C$^2$-LoRM module, which provides a compact policy parameterization for multi-skill locomotion. 
We then describe the contrastive modulation regularizer, which encourages the command embeddings and their induced policy adaptations to be consistent during joint training.

\subsection{C$^2$-LoRM Architecture}
To accommodate the significant dynamic variations across heterogeneous locomotion skills, we extend the static LoRA architecture into a dynamically modulated framework. Unlike MoE-based architectures that decouple gradients by switching between independent sub-networks, C$^2$-LoRM confines skill-specific policy adaptations within a low-rank latent space, using the command signal to dynamically modulate the affine transformation of this subspace. 

\begin{figure}[t]
    \centering
    \includegraphics[width=\columnwidth]{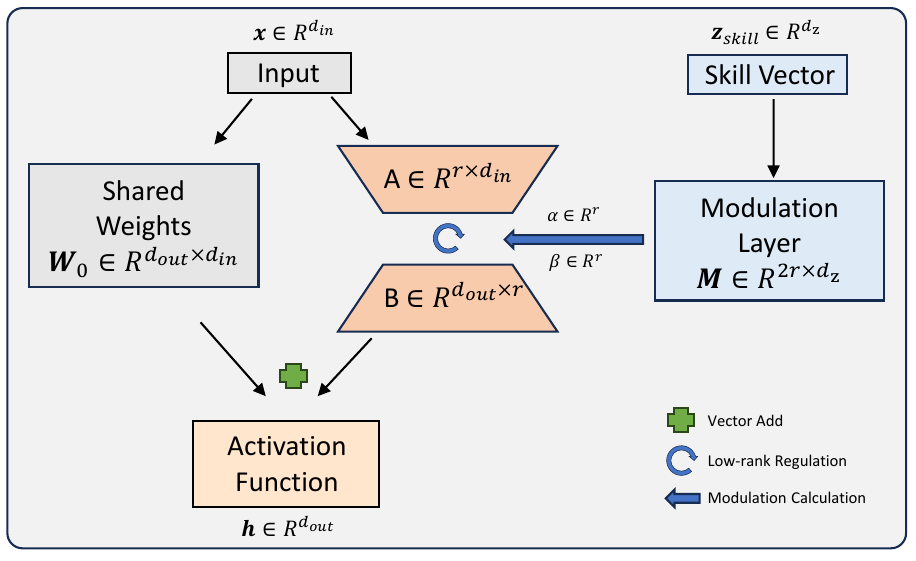}
        \vspace{-4mm}
    \caption{Network architecture of C$^2$-LoRM. The module comprises a shared linear layer (left) and a parallel low-rank dynamic modulation branch (right). The down-projected input features are modulated element-wise using parameters generated from the skill representation $z_{skill}$. The resulting low-rank residual is added to the shared backbone features, enabling command-conditioned skill modulation with minimal parameter overhead.}
    \label{fig:cmlora}
\end{figure}

As illustrated in Fig. \ref{fig:cmlora}, for a linear transformation layer within the actor network with input $x \in \mathbb{R}^{d_{\mathrm{in}}}$, the shared branch $W_0$ captures skill-agnostic locomotion features, such as balance regulation and velocity tracking. 
In parallel, C$^2$-LoRM introduces a command-conditioned low-rank residual branch in which the latent skill representation $z_{skill}$ serves as an external conditioning signal. This branch consists of a down-projection matrix $A \in \mathbb{R}^{r \times d_{in}}$ and an up-projection matrix $B \in \mathbb{R}^{d_{out} \times r}$, where $r \ll \min(d_{in}, d_{out})$. Within this low-rank subspace, $z_{skill}$ passes through a lightweight modulation layer $M$ to generate scaling factors $\alpha \in \mathbb{R}^r$ and translation biases $\beta \in \mathbb{R}^r$ tailored to the specific network layer. The mathematical formulation of this low-rank dynamic modulation term is given by
\begin{equation}
\Delta h(x, z_{skill}) = B \left( (Ax) \odot \alpha + \beta \right),
\end{equation}
where $x$ is the input and $\odot$ denotes the Hadamard product. 

The final output of the layer is formed by adding this dynamic modulation residual to the shared backbone features, followed by an activation function $\sigma(\cdot)$ to yield the input for the subsequent layer.
Through this architecture, the network adaptively recombines features within more separable low-rank subspaces modulated by $z_{skill}$. 

Note that the system aggregates the modulation parameters ($\alpha, \beta$) from all controlled layers into a unified vector $m_t$. This vector characterizes the internal structural adaptations of the network for a specific command and is extracted exclusively during the training phase for contrastive regularization.

\subsection{Contrastive Modulation Regularization}
Although command modulation provides a compact mechanism for skill-specific adaptation, jointly training heterogeneous skills may still lead to entangled modulation patterns. 
For example, commands corresponding to rolling, bipedal walking, and jumping may induce similar low-rank adaptations even though their contact dynamics differ substantially. Such representation overlap can increase task interference and cause unstable transitions between locomotion modes.

\begin{figure}[t]
    \centering
    \includegraphics[width=\columnwidth]{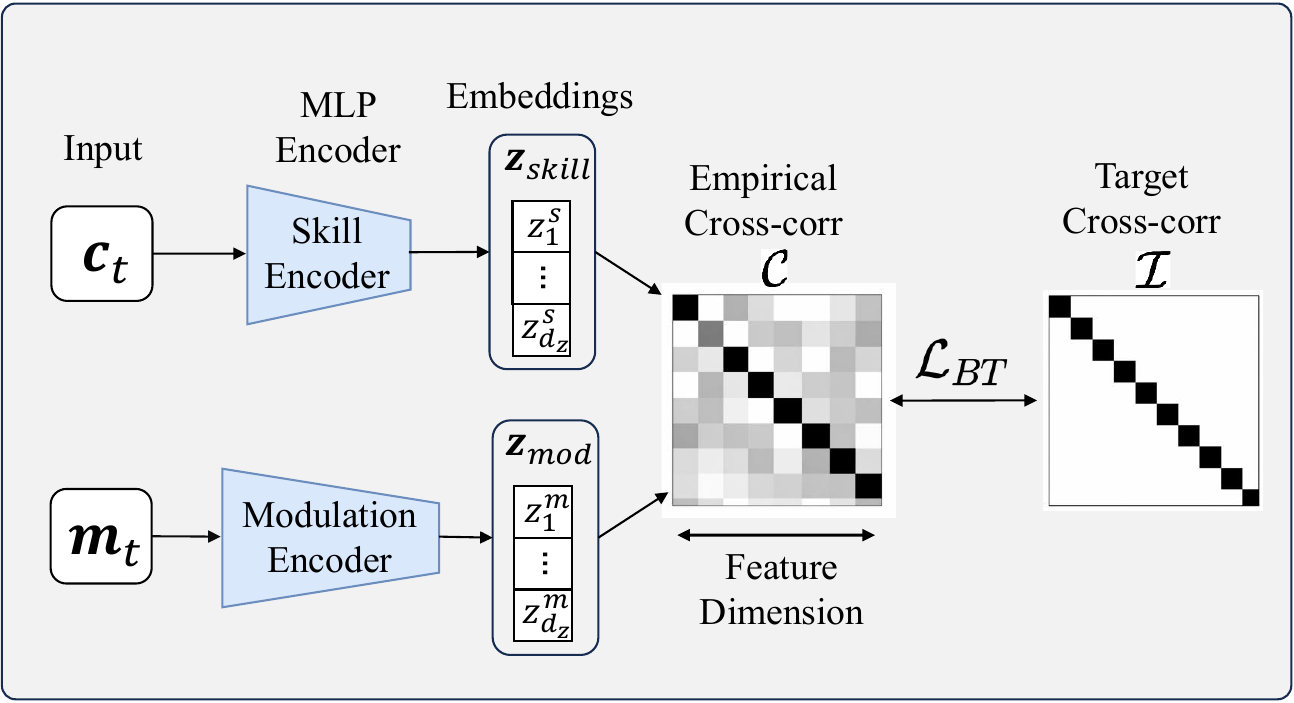}
        \vspace{-4mm}
    \caption{Contrastive modulation regularization based on Barlow Twins. Distinct MLPs project $\boldsymbol{c}_t$ and $\boldsymbol{m}_t$ into embeddings $\boldsymbol{z}_{skill}$ and $\boldsymbol{z}_{mod}$. The $\mathcal{L}_{BT}$ loss drives their cross-correlation matrix $\mathcal{C}$ towards the identity $\mathcal{I}$, enforcing semantic consistency (diagonal) and redundancy reduction (off-diagonal) for negative-free feature decoupling.}
    \label{fig:bt_detail}
\end{figure}

To address this issue, we introduce a negative-free contrastive regularization objective based on the Barlow Twins principle~\cite{pmlr-v139-zbontar21a}. 
As illustrated in Fig.~\ref{fig:bt_detail}, the goal is to make the command embedding $z_{\mathrm{skill}}$ consistent with the modulation pattern induced inside the policy. 
Specifically, the modulation vector $m_t$ is projected by a modulation encoder into
\begin{equation}
    z_{\mathrm{mod}} = E_{\mathrm{mod}}(m_t),
\end{equation}
where $z_{\mathrm{mod}} \in \mathbb{R}^{d_z}$ has the same dimension as $z_{\mathrm{skill}}$.

The consistency between commands and their induced structural adaptations is enforced by computing the cross-correlation matrix $\mathcal{C}$ between batch-normalized $z_{skill}$ and $z_{mod}$:
\begin{equation}
\mathcal{C}_{ij} = \frac{1}{B} \sum_{b=1}^{B} z_{skill, i}^{(b)} z_{mod, j}^{(b)},
\end{equation}
where $B$ denotes the batch size. The corresponding Barlow Twins loss function is formulated as
\begin{equation}
\mathcal{L}_{BT} = \sum_{i} (1 - \mathcal{C}_{ii})^2 + \lambda \sum_{i \neq j} \mathcal{C}_{ij}^2.
\label{eq:bt_loss}
\end{equation}
This loss function penalizes redundant correlations across different skill dimensions, ensuring that the modulation representations remain independent and consistent with the latent skill variables. By encouraging redundancy reduction in the latent dimensions of heterogeneous skills, this mechanism effectively optimizes the specialization of individual tasks within their respective subspaces, thereby mitigating task interference and providing a stable feature foundation for smooth modality transitions across complex terrains.

 \section{Experiment Results}

\subsection{Experimental Setup}
\label{sec:exp_setup}

We evaluate the C$^3$-LoRM framework on the TRON-1 wheel-legged robot from LimX Dynamics \cite{limxdynamics_tron1_spec}. The platform features two actuated wheels and six leg joints.

\textbf{Training Settings:} All compared methods are trained using five random seeds, 4096 parallel Isaac Gym environments, identical PPO settings, and 35,000 iterations on the same RTX 3090. Training is deemed practically converged when the relative changes in reward, episode length, and terrain level between the final two 1,000-iteration windows are below 1\% with no persistent trend; all methods satisfy this at 35,000 iterations, so we evaluate \texttt{model\_35000} and report five-seed mean $\pm$ sample std averaged over iterations 34,001--35,000. Terrain level is the curriculum level averaged over all gaits; larger values indicate harder terrain. Episodes last up to 20 s, commands resample every 10 s, and the mode is fixed per episode. Simulation, policy, and low-level control run at 400, 100, and 500 Hz ($K_p=42$, $K_d=2.5$).

\textbf{Domain Randomization:} To bridge the sim-to-real gap, we perturb ground friction, base mass, link inertia, IMU orientation ($\pm1.2^\circ$), and latency ($0$--$20$ ms). Table~\ref{tab:domain_randomization} lists the DR ranges; further details are in the supplementary material.

\begin{table}[htbp]
\centering
\caption{Domain Randomization Parameters}
\label{tab:domain_randomization}
\begin{tabular}{lcc}
\toprule
\textbf{Parameter} & \textbf{Range} & \textbf{Units} \\
\midrule
\multicolumn{3}{l}{\textit{Environment Physics}} \\
Ground Friction & $[0.2, 1.2]$ & - \\
Ground Restitution & $[0.0, 1.0]$ & - \\
External Push Velocity (Max) & $[-1.0, 1.0]$ & m/s \\
\midrule
\multicolumn{3}{l}{\textit{Robot Dynamics}} \\
Added Base Mass & $[-0.5, 2.0]$ & kg \\
CoM Offset ($x, y, z$) & $[-0.03, 0.03]$ & m \\
Link Inertia Scaling & $[0.8, 1.2]$ & - \\
\midrule
\multicolumn{3}{l}{\textit{Actuation \& Control}} \\
Motor Strength Scaling & $[0.8, 1.2]$ & - \\
PD Gains ($K_p, K_d$) Scaling & $[0.8, 1.2]$ & - \\
Default Joint Position Offset & $[-0.05, 0.05]$ & rad \\
\midrule
\multicolumn{3}{l}{\textit{Sensors \& Latency}} \\
IMU Orientation Offset & $[-1.2, 1.2]$ & deg \\
Control Latency ($dt=0.0025$s) & $[0, 8]$ & steps \\
\bottomrule
\end{tabular}
\end{table} 
\textbf{Baseline Policies:} We compare the full C$^3$-LoRM framework against three representative architectures:
\begin{enumerate}
    \item \textbf{MLP Baseline w/ Command}: A standard shared Multi-Layer Perceptron (MLP) policy, with the command augmented as part of the observation.
    \item \textbf{MoE-Loco}: A state-of-the-art MoE policy \cite{11246585} utilizing four independent experts.
    \item \textbf{Ours (w/o CL)}: An ablation of C$^2$-LoRM without contrastive regularization.
    \item \textbf{Ours}: The full C$^3$-LoRM policy with low-rank modulation and contrastive decoupling.
\end{enumerate}

\subsection{Multitask Performance}
\label{sec:multitask_perf}

\subsubsection{Simulation Experiments} We first evaluate our policy in simulation.

\textbf{Multi-Gait, Multi-Terrain Traversal:} The benchmark contains a 100 m mixed runway (rough slopes, ascending/descending stairs, and discrete obstacles) and 30 m terrain-specific tracks spanning multiple difficulty levels. Wheeled and bipedal modes are tested on all terrains, and jumping on rough terrain.

To provide a statistically robust assessment, we evaluate our policy using five random seeds (1, 2, 3, 4, 5), aggregating metrics across 128 parallel environments per task. This large-scale evaluation accounts for variations in initial states and procedural terrain generation. We report three primary metrics: 1) \textit{Success Rate}: the percentage of instances reaching the target distance (99 m for mixed, 29 m for single-terrain) within the timeout; 2) \textit{Average Pass Time}: traversal time for successful trials (failed trials receive the maximum timeout); 3) \textit{Average Travel Distance}: forward distance before termination. The timeout is 200 s/400 s for wheeled/bipedal gait on the mixed runway and 60 s for others.

\begin{table*}[!t]
\centering
\caption{ Simulation rollout results across five training seeds. Here (w), (b), and (j) denote wheeled, bipedal, and jumping locomotion, respectively.}
\label{tab:locomotion_multigait_multiterrain}
  \scriptsize
\setlength{\tabcolsep}{1.55pt}
\renewcommand{\arraystretch}{1.08}
\resizebox{\textwidth}{!}{\begin{tabular}{lccccccccc}
\toprule
Method & Mix (w) & Rough (w) & Stairs (w) & Discrete (w) & Mix (b) & Rough (b) & Stairs (b) & Discrete (b) & Rough (j) \\
\midrule
\multicolumn{10}{c}{Success rate (\%) $\uparrow$} \\
\cmidrule(lr){1-10}
C$^3$-LoRM & $\mathbf{85.50\pm3.68}$ & $\mathbf{97.50\pm1.94}$ & $\mathbf{86.72\pm3.42}$ & $96.09\pm2.07$ & $\mathbf{61.25\pm4.50}$ & $\mathbf{47.50\pm5.41}$ & $\mathbf{37.50\pm5.35}$ & $\mathbf{87.50\pm4.50}$ & $51.25\pm4.06$ \\
C$^3$-LoRM w/o CL & $60.20\pm7.27$ & $97.45\pm1.90$ & $29.96\pm15.01$ & $95.38\pm2.71$ & $34.56\pm6.60$ & $30.30\pm8.16$ & $28.49\pm6.59$ & $41.99\pm8.02$ & $45.12\pm25.69$ \\
MoE-Loco & $69.18\pm6.92$ & $96.90\pm1.99$ & $39.26\pm7.47$ & $\mathbf{96.49\pm2.66}$ & $25.54\pm10.09$ & $20.16\pm12.50$ & $24.72\pm7.92$ & $35.63\pm15.84$ & $\mathbf{58.24\pm23.81}$ \\
Shared MLP & $41.72\pm9.11$ & $17.92\pm7.05$ & $7.02\pm5.24$ & $75.80\pm7.81$ & $7.65\pm5.25$ & $7.40\pm2.92$ & $9.95\pm5.20$ & $5.00\pm3.87$ & $56.88\pm23.36$ \\
\midrule
\multicolumn{10}{c}{Average pass time (s) $\downarrow$} \\
\cmidrule(lr){1-10}
C$^3$-LoRM & $\mathbf{148.48\pm2.52}$ & $37.62\pm1.52$ & $\mathbf{39.60\pm2.51}$ & $37.56\pm2.56$ & $\mathbf{320.97\pm12.26}$ & $\mathbf{54.23\pm3.79}$ & $\mathbf{55.12\pm3.67}$ & $\mathbf{49.19\pm3.38}$ & $47.26\pm3.42$ \\
C$^3$-LoRM w/o CL & $167.44\pm4.84$ & $\mathbf{37.54\pm1.45}$ & $53.44\pm3.48$ & $37.89\pm2.87$ & $366.74\pm12.34$ & $57.62\pm1.72$ & $57.52\pm1.72$ & $56.00\pm1.03$ & $48.83\pm6.35$ \\
MoE-Loco & $161.46\pm4.61$ & $37.67\pm1.47$ & $51.28\pm1.73$ & $\mathbf{37.53\pm2.85}$ & $379.50\pm14.28$ & $58.51\pm1.81$ & $58.10\pm1.24$ & $56.82\pm2.03$ & $\mathbf{45.59\pm5.88}$ \\
Shared MLP & $179.75\pm6.07$ & $56.30\pm2.66$ & $58.76\pm1.22$ & $44.17\pm4.51$ & $387.82\pm7.43$ & $59.16\pm0.26$ & $59.41\pm0.32$ & $59.87\pm0.12$ & $45.93\pm5.77$ \\
\midrule
\multicolumn{10}{c}{Average travel distance (m) $\uparrow$} \\
\cmidrule(lr){1-10}
C$^3$-LoRM & $\mathbf{91.04\pm3.74}$ & $\mathbf{29.21\pm0.32}$ & $\mathbf{26.76\pm2.80}$ & $28.72\pm1.84$ & $\mathbf{75.07\pm5.02}$ & $\mathbf{22.34\pm3.73}$ & $\mathbf{15.50\pm2.53}$ & $\mathbf{26.16\pm2.50}$ & $18.13\pm1.37$ \\
C$^3$-LoRM w/o CL & $70.25\pm5.77$ & $29.00\pm0.42$ & $14.48\pm3.29$ & $28.88\pm0.60$ & $51.94\pm5.71$ & $15.77\pm3.31$ & $13.92\pm2.39$ & $16.07\pm1.53$ & $17.47\pm5.81$ \\
MoE-Loco & $77.38\pm5.49$ & $28.88\pm0.44$ & $16.51\pm1.64$ & $\mathbf{29.12\pm0.59}$ & $44.14\pm8.73$ & $12.90\pm4.54$ & $13.12\pm2.67$ & $14.85\pm3.03$ & $\mathbf{20.43\pm5.38}$ \\
Shared MLP & $55.58\pm7.23$ & $11.34\pm1.57$ & $9.45\pm1.15$ & $24.57\pm1.72$ & $28.67\pm4.54$ & $7.87\pm0.83$ & $10.01\pm2.10$ & $8.81\pm0.93$ & $20.13\pm5.28$ \\
\bottomrule
\end{tabular}}
 \end{table*}

 As shown in Table~\ref{tab:locomotion_multigait_multiterrain}, C$^3$-LoRM achieves the highest success rate in seven of the nine evaluated settings. The advantage is most pronounced on tasks that require substantial changes in contact and posture: relative to MoE-Loco, the success rate increases from $39.26\%$ to $86.72\%$ on \textit{Stairs (w)} and from $35.63\%$ to $87.50\%$ on \textit{Discrete (b)}. The corresponding pass-time and travel-distance results show the same overall trend, indicating that the command-modulated low-rank branches retain effective skill specialization across different gait--terrain combinations.

On \textit{Rough (j)}, C$^3$-LoRM achieves a success rate of
$51.25\pm4.06\%$, below MoE-Loco and Shared MLP by 6.99 and 5.63 percentage points, respectively, but with substantially lower
cross-seed variability. Compared with its variant without contrastive learning, it improves the mean success rate by 6.13 percentage points. These results indicate more consistent performance across training seeds, while highlighting rough-terrain jumping as a remaining limitation. The 100\% success rate achieved in flat-ground jumping (Table III in Supplementary Material) suggests that the limitation may be more closely related to terrain-dependent take-off and landing than to an inability of the shared policy to represent jumping.

\begin{figure}
    \centering
    \includegraphics[width=0.98\columnwidth]{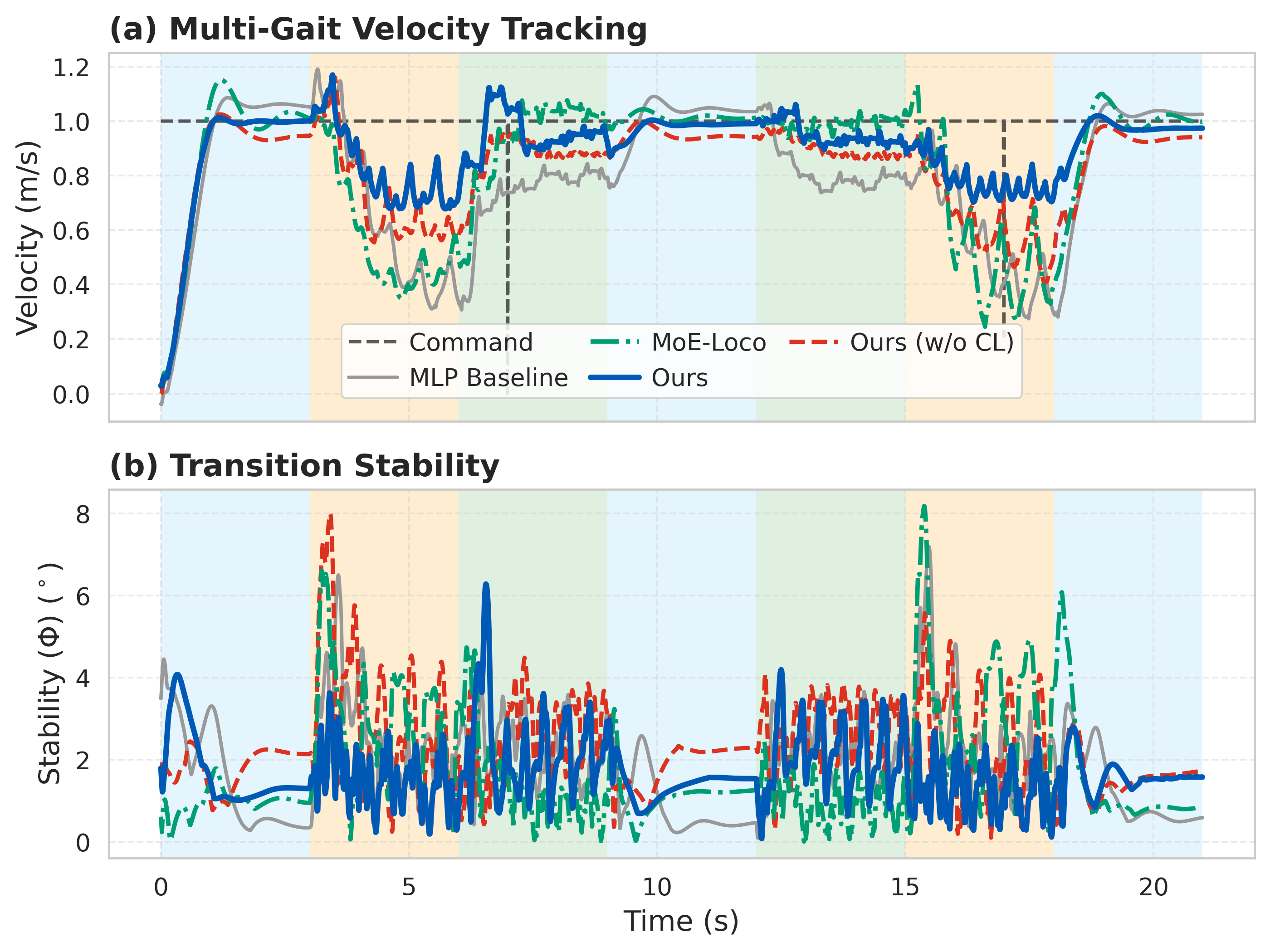}
    \vspace{-0.2cm}
    \caption{Comparison of multi-gait velocity tracking and attitude fluctuation during transitions at $v_x=1.0$~m/s. Shaded regions denote gait modes: blue (wheeled), yellow (bipedal), and green (jumping). %Our method significantly suppresses transient attitude spikes and reduces base-velocity tracking error, maintaining superior stability compared to baselines during aggressive mode switching.
    }
    \label{fig:switching}
\end{figure}

\begin{figure}
    \centering
    \includegraphics[width=0.98\columnwidth]{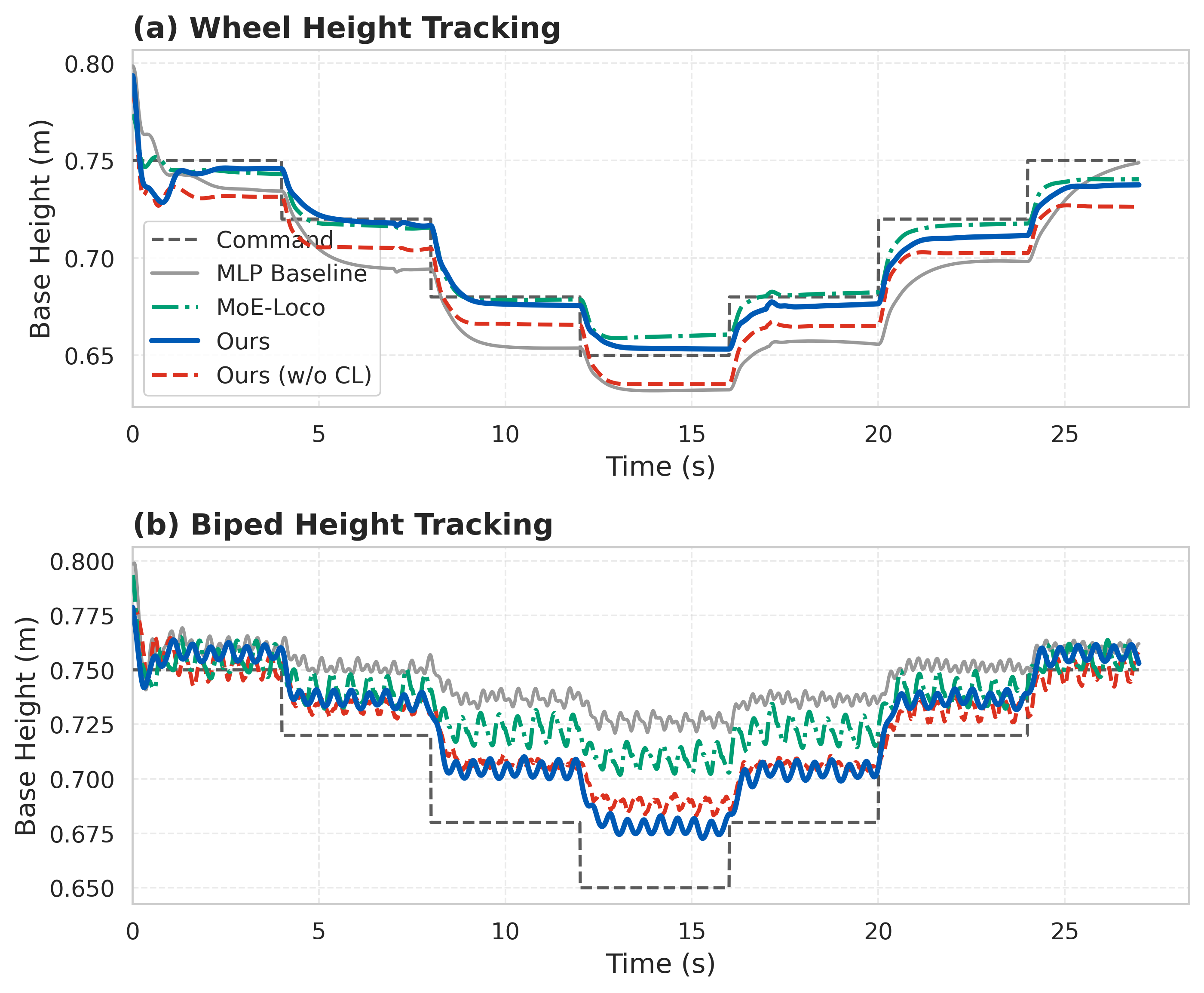}
        \vspace{-4mm}
    \caption{Base-height tracking comparison under $v_x=1.0$~m/s with periodically switched commanded base height.}
    \label{fig:height_tracking}
\end{figure}

\textbf{Gait Switching and Base-Height Tracking:} Figs.~\ref{fig:switching}--\ref{fig:height_tracking} and Table~\ref{tab:switch_height_metrics} summarize the switching smoothness and command-conditioned base-height tracking performance. For the transition experiment, we evaluate gait switching under a constant forward command $v_x=1.0$~m/s. The shaded regions indicate gait modes: blue for wheeled, yellow for bipedal, and green for jumping. For the base-height tracking experiment, we apply a constant $v_x=1.0$~m/s command while periodically switching the commanded base height.

 Table~\ref{tab:switch_height_metrics} reports velocity/height MSE, attitude fluctuation $\Phi=\operatorname{std}(\phi)+\operatorname{std}(\theta)$, and mean squared action rate $T^{-1}\sum_t\|a_t-a_{t-1}\|^2$; lower is better for all metrics.

\begin{table}[!t]
    \centering
    \caption{Simulation metrics for multi-gait switching and base-height tracking (mean $\pm$ std).}
    \label{tab:switch_height_metrics}
    \scriptsize
    \setlength{\tabcolsep}{1.8pt}
    \renewcommand{\arraystretch}{1.0}
    \resizebox{\columnwidth}{!}{\begin{tabular}{lccc|cc}
    \toprule
Method & Vel. MSE & Stab. $\Phi$ & Smooth. & Wheel $h$ MSE & Biped $h$ MSE \\
& ($\mathrm{m^2/s^2}$, $\downarrow$) & ($^\circ$, $\downarrow$) & ($\downarrow$) & ($\mathrm{m^2}$, $\downarrow$) & ($\mathrm{m^2}$, $\downarrow$) \\
    \midrule
    MLP Baseline & $0.1368\pm0.0150$ & $1.4422\pm0.1214$ & $1.5539\pm0.3425$ & $0.0008\pm0.00002$ & $0.0022\pm0.0008$ \\
    MoE-Loco & $0.1349\pm0.0620$ & $2.0982\pm0.1015$ & $0.8177\pm0.3235$ & $\mathbf{0.00005\pm0.00001}$ & $0.0012\pm0.0005$ \\
    Ours (w/o CL) & $0.0756\pm0.0400$ & $1.8030\pm0.1425$ & $0.7792\pm0.1235$ & $0.00007\pm0.00003$ & $\mathbf{0.0005\pm0.0001}$ \\
    Ours & $\mathbf{0.0292\pm0.0050}$ & $\mathbf{1.1915\pm0.1510}$ & $\mathbf{0.6982\pm0.1324}$ & $\mathbf{0.00005\pm0.00001}$ & $\mathbf{0.0005\pm0.0001}$ \\
    \bottomrule
    \end{tabular}
    }
\end{table} 
As summarized in Table~\ref{tab:switch_height_metrics}, C$^3$-LoRM achieves the lowest velocity MSE ($0.0292\pm0.0050\,\mathrm{m^2/s^2}$, a 78.4\% reduction over MoE-Loco) and lowest attitude fluctuation ($\Phi = (1.1915\pm0.1510)^\circ$), avoiding the velocity sags and oscillations seen in MLP and MoE-Loco during wheeled-to-bipedal transitions (Fig.~\ref{fig:switching}).

For base-height tracking (Fig.~\ref{fig:height_tracking}), C$^3$-LoRM closely tracks height commands in both modes. `Ours (w/o CL)' already improves bipedal height MSE over MoE-Loco ($0.0005\pm0.0001$ vs.\ $0.0012\pm0.0005\,\mathrm{m^2}$), while full C$^3$-LoRM further improves stability and action smoothness.

\subsubsection{Real-World Experiments}

\begin{figure*}[t] % 注意这里的星号 * 和 [t]
    \centering
    
    \subfloat[Multi-gait switching (\textit{wheeled} $\rightarrow$ \textit{bipedal} $\rightarrow$ \textit{jumping} every 2.4 m).]{
        \includegraphics[width=0.76\textwidth]{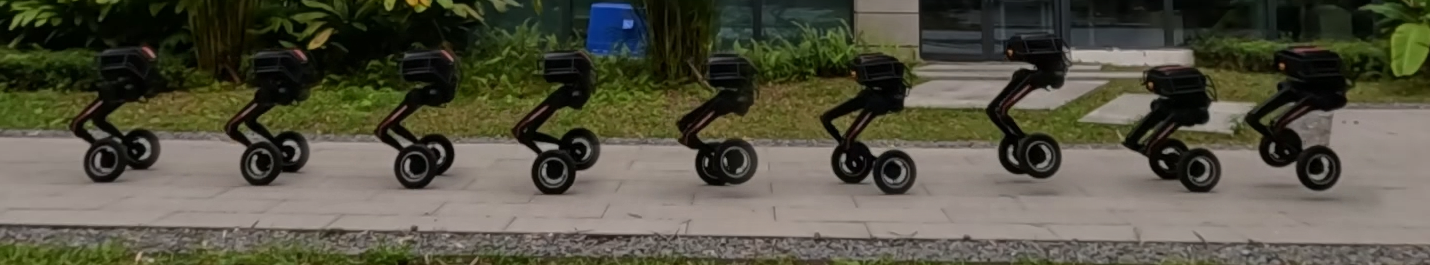}
        \label{fig:real_gait_switch}
            \vspace{-4mm}
    } \\ 
    \subfloat[Wheeled mixed-terrain traversal.]{
        \includegraphics[width=0.76\textwidth]{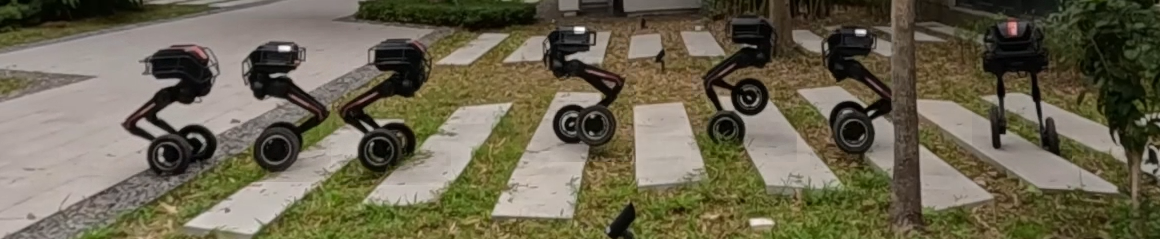}
        \label{fig:real_wheel}
            \vspace{-4mm}
    } \\ 
    \subfloat[Bipedal mixed-terrain traversal.]{
        \includegraphics[width=0.76\textwidth]{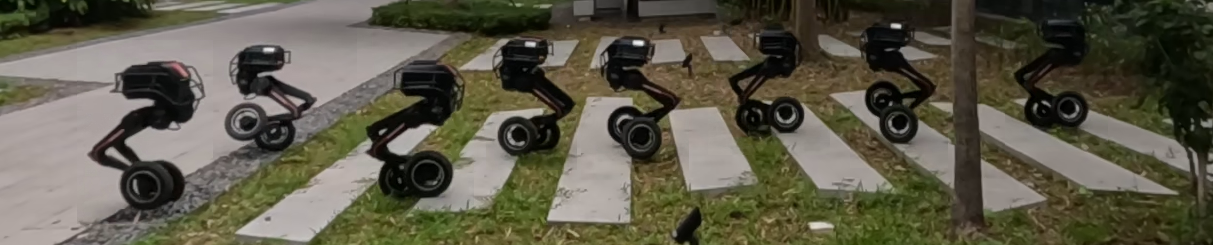}
        \label{fig:real_biped}
    }
 %\vspace{-4mm}
    \caption{Snapshots of the policy of C$^3$-LoRM deployed on the physical TRON-1 wheel-legged robot.}
    \label{fig:real_three_experiment}
\end{figure*}

\begin{figure}[!t]
    \centering
    \includegraphics[width=0.86\columnwidth]{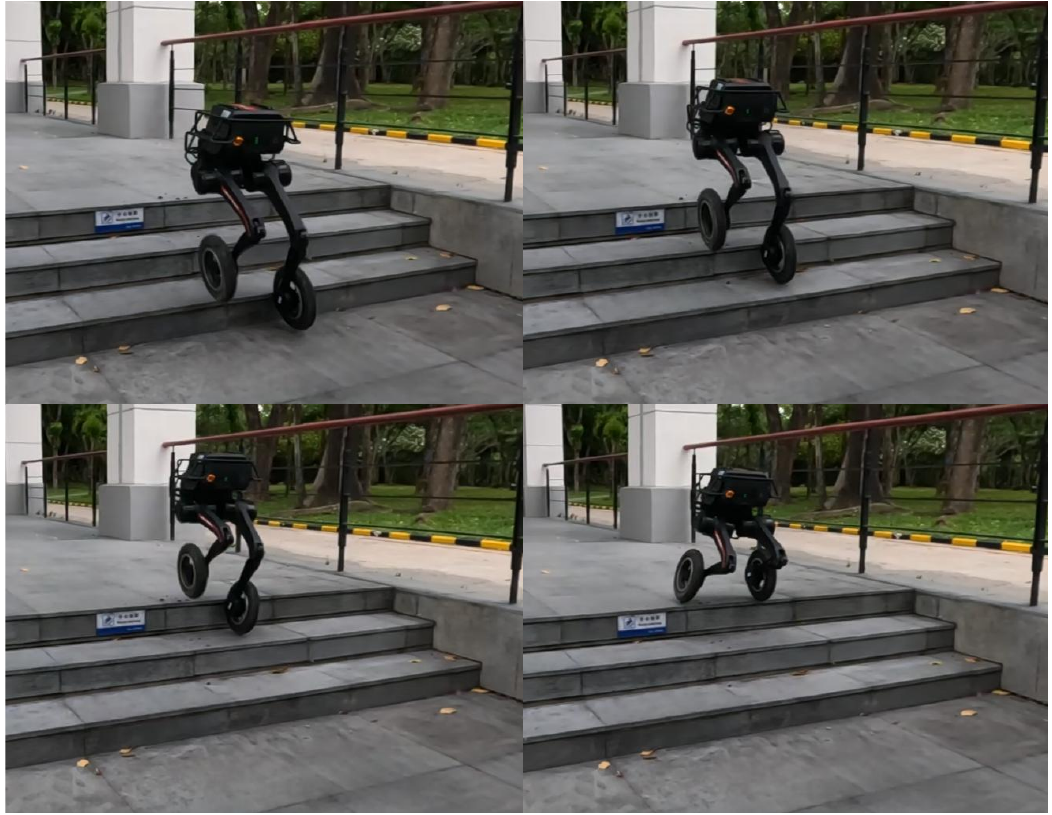}
       % \vspace{-4mm}
    \caption{Continuous stair ascent on three consecutive 12--15 cm steps.}
    \label{fig:real_stairs}
\end{figure}

One representative training seed per method is deployed zero-shot on TRON-1 across four tasks (Figs.~\ref{fig:real_three_experiment}--\ref{fig:real_stairs}, Table~\ref{tab:real_world_task_centric}). Mixed-terrain and stair tasks run 5 trials each (successful if completed without falling or intervention), whereas multi-gait switching reports the representative-seed completion time.

\textbf{Multi-Gait Switching:} On a 7.2\,m flat track at $v_x=0.7$\,m/s, commands switch every 2.4\,m (wheeled $\rightarrow$ bipedal $\rightarrow$ jumping). C$^3$-LoRM finishes in \textbf{16\,s}, versus 18, 22, and 28\,s for Ours (w/o CL), MoE-Loco, and MLP in representative-seed deployment, as baselines struggle with bipedal coordination.

\textbf{Mixed-Terrain Traversal:} On a 36\,cm gravel path plus seven stepping stones (5 trials per representative seed), C$^3$-LoRM and MoE-Loco both achieve 5/5 in wheeled mode (MoE-Loco is slower with more slip), whereas Ours (w/o CL) scores 2/5 due to wheel slip and snagging. In bipedal mode, C$^3$-LoRM achieves 5/5 and Ours (w/o CL) 4/5, while MoE-Loco fails all 5 trials.

\textbf{Continuous Stair Ascent:} 
The robot is challenged with three consecutive 12--15\,cm steps. As shown in Table~\ref{tab:real_world_task_centric}, only our C$^3$-LoRM policy reliably climbs all steps (5/5). The MLP baseline falls due to insufficient foot clearance, and MoE-Loco loses balance after the first step. The ablation `{Ours (w/o CL)}' reaches the second step but eventually fails at the third, highlighting that contrastive learning is essential for whole-body coordination in continuous stair climbing.

\begin{figure*}[t]
    \centering
    \subfloat[Fall recovery from fallen configuration I.]{%
        \includegraphics[width=0.76\linewidth]{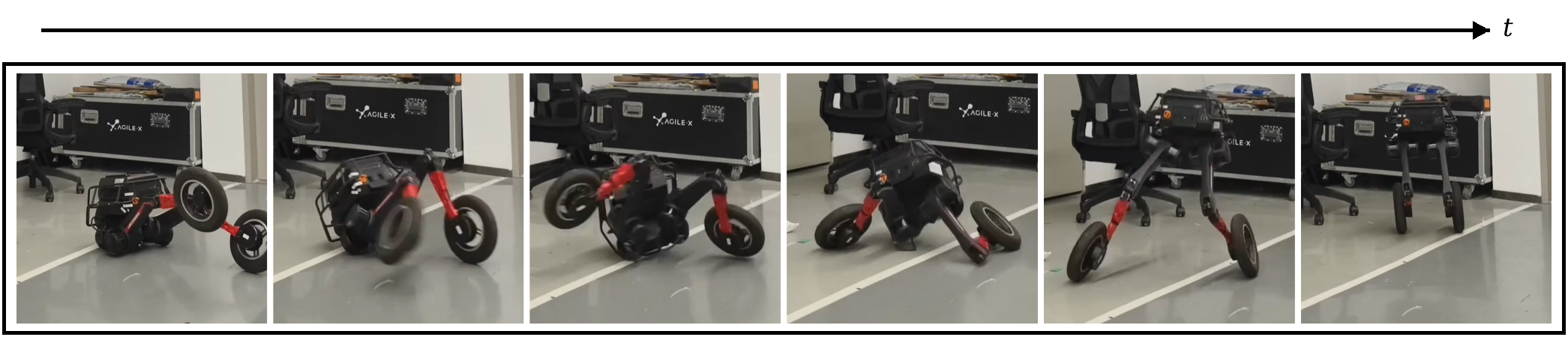}%
        \label{fig:added_skill_recovery_1}%
    }\\[-0.15em]
    \subfloat[Fall recovery from fallen configuration II.]{%
        \includegraphics[width=0.76\linewidth]{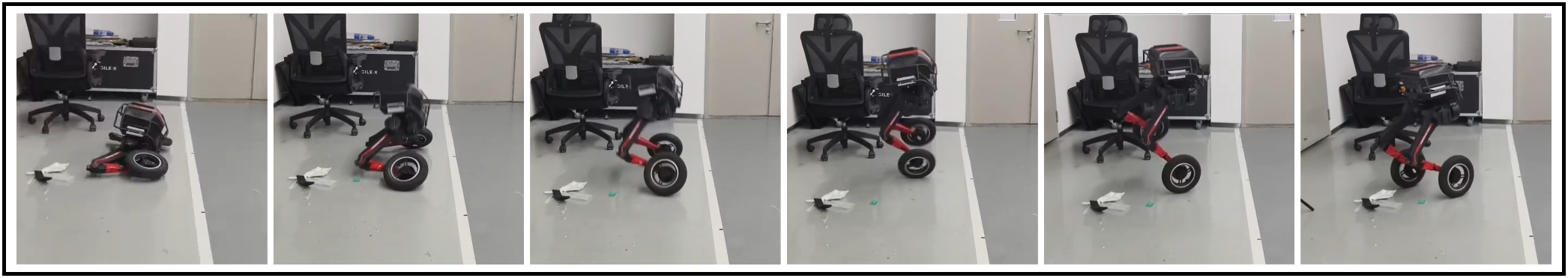}%
        \label{fig:added_skill_recovery_2}%
    }\\[-0.15em]
    \subfloat[High-speed in-place spinning at $20\,\mathrm{rad/s}$.]{%
        \includegraphics[width=0.76\linewidth]{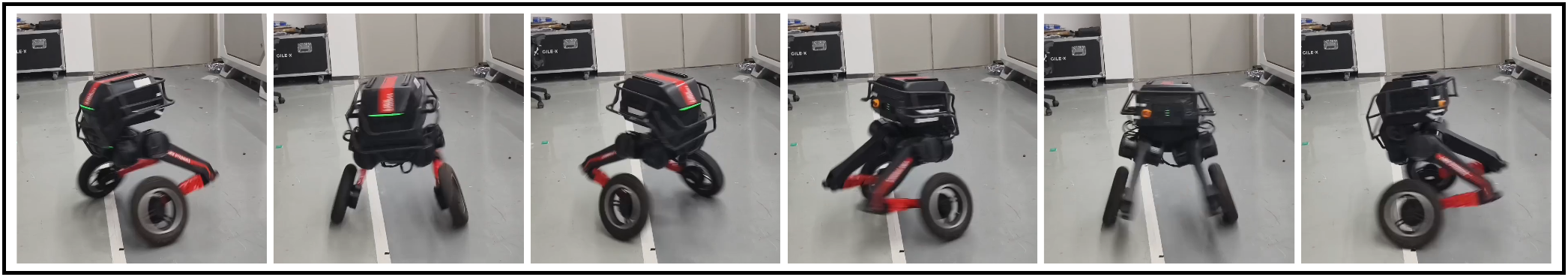}%
        \label{fig:added_skill_spin}%
    }
    \caption{Real-robot demonstration of two additional skills: self-righting from two fallen configurations and high-speed in-place spinning.}
    \label{fig:added_skills}
\end{figure*}

\begin{table}[t]
\centering
\caption{Real-world switching time (representative seed) and terrain-traversal success rate (5 trials per representative seed).}
\label{tab:real_world_task_centric}
\small
\resizebox{\linewidth}{!}{\begin{tabular}{l c ccc}
\toprule
\textbf{Method} & \textbf{Switching} & \multicolumn{2}{c}{\textbf{Mixed Terrain}} & \textbf{Stairs} \\
\cmidrule(lr){3-4}
 & (Time $\downarrow$) & (Wheeled $\uparrow$) & (Bipedal $\uparrow$) & (Success $\uparrow$) \\
\midrule
MLP Baseline & 28\,s & 0/5 & 0/5 & 0/5 \\
MoE-Loco & 22\,s & \textbf{5/5} & 0/5 & 0/5 \\
Ours (w/o CL) & 18\,s & 2/5 & 4/5 & 0/5 \\
\textbf{Ours (Full)} & \textbf{16\,s} & \textbf{5/5} & \textbf{5/5} & \textbf{5/5} \\
\bottomrule
\end{tabular}
}
\end{table} 
  \textbf{Extension to More Distinct Skills:} The preceding experiments evaluate five skills: wheeled locomotion, bipedal walking, jumping, continuous base-height regulation, and terrain traversal. To assess whether the framework can accommodate additional
behaviors, the full C$^3$-LoRM framework is further extended to include fall recovery/self-righting and high-speed spinning, bringing the demonstrated repertoire to seven skills. Figure~\ref{fig:added_skills} shows two recovery sequences from different fallen configurations and a $20\,\mathrm{rad/s}$ spin sequence on the physical robot. Detailed motions can be seen in the supplementary video.

\captionsetup[subfloat]{justification=centering,singlelinecheck=true}

\subsection{Training Performance}
\begin{figure}[htbp]
    \centering
    \includegraphics[width=\linewidth]{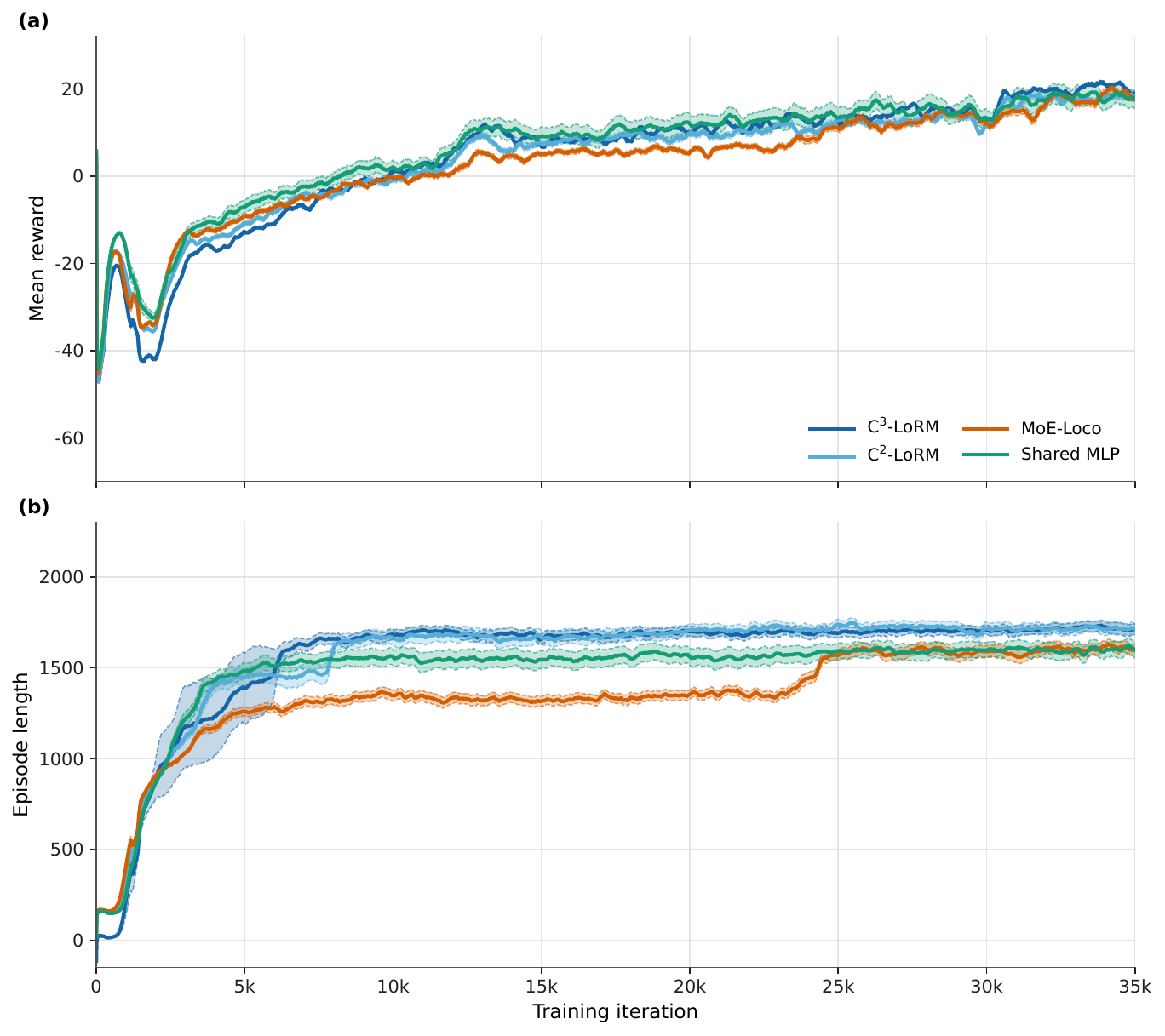}
        \vspace{-4mm}
    \caption{Five-seed training dynamics over the common 0--35,000-iteration training interval. The top and bottom panels show mean reward and episode length, respectively. Lines denote the cross-seed mean, and shaded regions denote the sample standard deviation.}
    \label{fig:training_performance}
\end{figure}

Figure~\ref{fig:training_performance} shows the five-seed learning curves of mean reward and episode length over 0--35,000-iteration training process. Mean reward reflects optimization of the multi-skill objective, while episode length measures how consistently the balancing robot avoids falls and other early terminations. Lines and shaded regions denote the cross-seed mean and sample standard deviation, respectively. Table~\ref{tab:five_seed_training} reports the final statistics at the 35,000-iteration checkpoint.

At convergence, C$^3$-LoRM obtains the highest reward ($19.03\pm0.32$) and terrain level ($4.993\pm0.105$), together with an episode length of $1712.3\pm29.1$. Removing contrastive regularization slightly increases the episode length to $1714.8\pm29.9$, but reduces both reward and terrain level. Shared MLP and MoE-Loco converge to lower rewards and shorter episode length. These results indicate that the proposed modulation regularization improves task performance and terrain progression without compromising sustained locomotion stability.

\begin{table}[t]
\centering
\caption{Training metrics averaged over the final 1,000
iterations of 35,000-iteration runs, reported as the mean
$\pm$ sample standard deviation across five seeds.}
\label{tab:five_seed_training}
\footnotesize
\setlength{\tabcolsep}{3.2pt}
\begin{tabular}{lccc}
\toprule
  Method & Reward ($\uparrow$) & Episode length ($\uparrow$) &
  Terrain level ($\uparrow$) \\
\midrule
 C$^3$-LoRM   & $\mathbf{19.03\pm0.32}$ & $1712.3\pm29.1$ & $\mathbf{4.993\pm0.105}$ \\
 w/o CL & $18.12\pm0.72$ & $\mathbf{1714.8\pm29.9}$ & $4.790\pm0.097$ \\
Shared MLP & $17.72\pm1.97$ & $1594.9\pm42.0$ & $4.195\pm0.192$ \\
 MoE-Loco   ($E=4$) & $17.90\pm1.31$ & $1622.5\pm32.2$ & $4.785\pm0.165$ \\
\bottomrule
\end{tabular}
\end{table}

\subsection{Capacity and Objective Ablations}
Table~\ref{tab:capacity_sensitivity} reports the five-seed capacity sweep. At $r=8$, C$^3$-LoRM uses 1.660M parameters versus 2.537M for the four-expert MoE configuration (34.6\% fewer). Increasing rank from 4 to 8 yields a clear improvement, while $r=16$ gives only a small additional gain; hence $r=8$ offers a favorable accuracy--capacity tradeoff. For MoE-Loco, $E=4$ achieves the highest mean reward and episode length, while $E=6$ offers a slightly higher terrain
level at the cost of more parameters and lower performance
on the other two metrics. We thus use $E=4$ in the
comparison.

\begin{table}[t]
\centering
\caption{Effect of model capacity on performance after 35,000 training iterations (five seeds).}
\label{tab:capacity_sensitivity}
\footnotesize
\setlength{\tabcolsep}{2.8pt}
\resizebox{\columnwidth}{!}{\begin{tabular}{llcccc}
\toprule
  Family & Capacity & Params (M) ($\downarrow$) & Reward ($\uparrow$) & Episode
  ($\uparrow$) & Terrain ($\uparrow$) \\
\midrule
C$^3$-LoRM & $r=4$ & \textbf{1.644} & $15.39\pm1.80$ & $1614.1\pm41.6$ & $4.705\pm0.367$ \\
 & $r=8$ & 1.660 & $19.03\pm0.32$ & $1712.3\pm29.1$ & $4.993\pm0.105$ \\
 & $r=16$ & 1.691 & $\mathbf{19.35\pm0.72}$ & $\mathbf{1717.4\pm37.5}$ & $\mathbf{5.031\pm0.169}$ \\
\midrule
MoE-Loco & $E=2$ & \textbf{1.671} & $16.26\pm0.93$ & $1575.6\pm28.1$ & $4.495\pm0.124$ \\
 & $E=3$ & 2.104 & $17.76\pm0.81$ & $1602.5\pm29.9$ & $4.776\pm0.174$ \\
 & $E=4$ & 2.537 & $\mathbf{17.90\pm1.31}$ & $\mathbf{1622.5\pm32.2}$ & $4.785\pm0.165$ \\
 & $E=6$ & 3.404 & $16.61\pm1.72$ & $1607.2\pm39.2$ & $\mathbf{4.833\pm0.092}$ \\
\bottomrule
\end{tabular}}
\end{table}

We also compare representation objectives using the same rank-8 actor (Table~\ref{tab:representation_objectives}). InfoNCE treats each command embedding and its induced modulation as a positive pair and other mini-batch samples as negatives. Its five-seed results exhibit a lower mean reward with substantially larger variation, a shorter average episode, and substantially higher learning time per iteration than Barlow Twins.%, consistent with nearby continuous commands being treated as false negatives; Barlow Twins do not requires in-batch negatives.

For DIAYN-style training, the discrete mode serves as the skill label and a discriminator predicts it from command-free physical state. The resulting diversity reward is added to the same task reward used by the other variants. DIAYN yields longer episodes, but Barlow Twins achieves higher task reward and terrain level by aligning the full continuous command with its modulation.

  \begin{table}[t]
 \centering
\caption{ Representation-objective comparison at 35,000 iterations (five seeds).}
  \label{tab:representation_objectives}
 \footnotesize
  \setlength{\tabcolsep}{2.0pt}
\begin{tabular}{lcccc}
 \toprule
  Objective  &   Reward ($\uparrow$) &   Episode ($\uparrow$) &   Terrain ($\uparrow$)& s/iter. ($\downarrow$) \\
\midrule
  Barlow Twins  &   $\mathbf{19.03\pm0.32}$  &   $1712.3\pm29.1$  &   $\mathbf{4.993\pm0.105}$ & \textbf{1.717}  \\
  InfoNCE  &   $8.19\pm7.76$  &   $1399.0\pm318.6$  &   $3.223\pm0.128$ & 3.222  \\
  DIAYN-style  &   $14.22\pm2.14$  &   $\mathbf{1844.0\pm4.7}$  &   $4.512\pm0.088$ & 1.762  \\
\bottomrule
\end{tabular}
\end{table}

 \subsection{Latent Space Analysis}
\label{sec:latent_analysis}

To assess whether the command-modulated features are effectively disentangled across diverse gaits, we visualize the learned latent representations via t-SNE and provide a quantitative analysis using distance-based metrics. 

\begin{table}[h]
\centering
\caption{Quantitative analysis of latent space separability (mean $\pm$ std). }
\label{tab:latent_metrics}
\small
\renewcommand{\arraystretch}{1.2}
\setlength{\tabcolsep}{3.5pt}
\begin{tabular}{lccc}
\toprule
\textbf{Method} & \textbf{Intra ($\downarrow$)} & \textbf{Inter ($\uparrow$)} & \textbf{Ratio ($S$) ($\uparrow$)} \\
\midrule
Ours (w/o CL) & $30.70\pm1.50$ & $53.58\pm3.54$ & $1.75\pm0.14$ \\
\textbf{Ours (Full)} & $\mathbf{28.42\pm1.00}$ & $\mathbf{59.33\pm3.12}$ & $\mathbf{2.09\pm0.13}$ \\
\bottomrule
\end{tabular}
\end{table} \begin{figure}
    \centering
    \includegraphics[width=0.98\columnwidth]{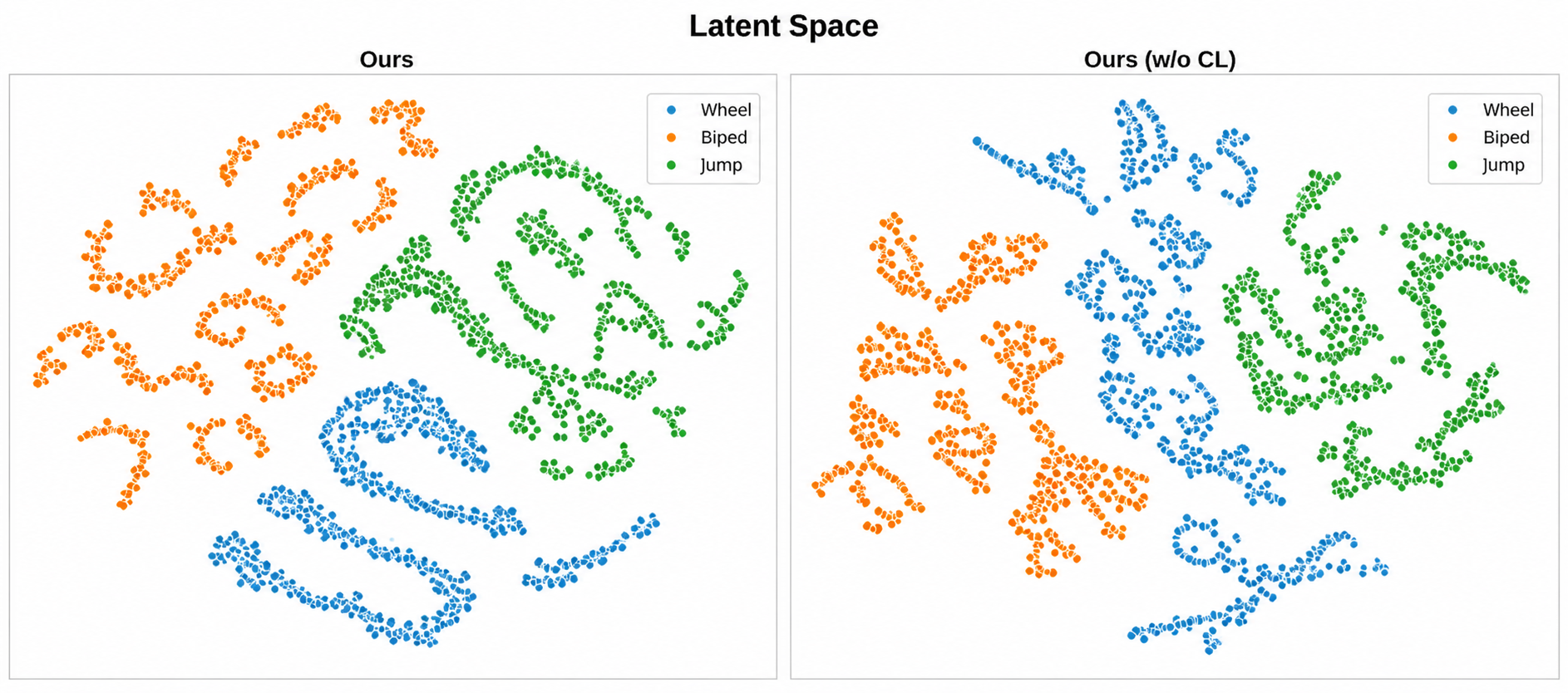}
        \vspace{-2mm}
    \caption{T-SNE visualization of the modulated latent space for our method (left) and the non-contrastive ablation (right). %Colors indicate gait commands: wheeled (blue), bipedal (yellow), and jumping (green). Our method exhibits significantly sharper cluster boundaries and higher task-wise separability.
    }
    \label{fig:tsne}
\end{figure}
\textbf{Quantitative Metric:} We define the \textit{Separation Ratio} ($S$) as the ratio of the average inter-class distance to the average intra-class distance: $S = d_{\text{inter}} / d_{\text{intra}}$. Here, $d_{\text{inter}}$ measures the Euclidean distance between the centroids of different gait clusters (larger is better), while $d_{\text{intra}}$ measures the average spread within each cluster (smaller is better). A higher ratio $S$ indicates that the latent space is both more discriminative between tasks and more compact within each task.

\textbf{Results and Visualization:} As summarized in Table~\ref{tab:latent_metrics}, our full policy achieves a separation ratio of $\mathbf{2.09\pm0.13}$, achieving a 19.4\% improvement over the non-contrastive ablation ($1.75\pm0.14$). This quantitative gain is attributed to our method's ability to simultaneously enlarge inter-class separation ($59.33\pm3.12$ vs. $53.58\pm3.54$) and compress intra-class variance ($28.42\pm1.00$ vs. $30.70\pm1.50$). 

As shown by the T-SNE visualization in Fig.~\ref{fig:tsne}, although the non-contrastive variant exhibits some degree of separability, the added contrastive regularization further compacts the distributions, effectively reducing feature overlap among heterogeneous locomotion commands. Furthermore, it shows that there exist direct paths crossing any two gaits in our method, but if switching between bipedal and jump gaits using the non-contrastive variant, it needs to cross an intermediate wheeled gait. The structural refinement not only helps suppress cross-task interference but also increases smooth switching among different gaits.

   \subsection{Latent Interpolation and Unseen Command Combinations}
  We further evaluate how the learned representation behaves between skills. Using the
  policies trained for 35,000 iterations across five random seeds, we freeze the policy parameters
  and interpolate between each pair of Wheel, Biped, and Jump embeddings. The endpoint embeddings are
  generated by the trained skill encoder $E_{\mathrm{skill}}$ rather than being manually assigned.
  For a given forward-velocity command and target height, we construct two command vectors $c_A$ and
  $c_B$ with the same continuous command values but different locomotion-mode indicators
  corresponding to endpoint skills $A$ and $B$. Their embeddings are obtained as
  $z_A=E_{\mathrm{skill}}(c_A)$ and $z_B=E_{\mathrm{skill}}(c_B)$. Given these two skill embeddings,
  their interpolation is defined as $z(\alpha)=(1-\alpha)z_A+\alpha z_B$, where $
  \alpha\in\{0,0.25,0.5,0.75,1\}$.

\begin{figure*}[t]
    \centering
    \includegraphics[width=0.65\textwidth]{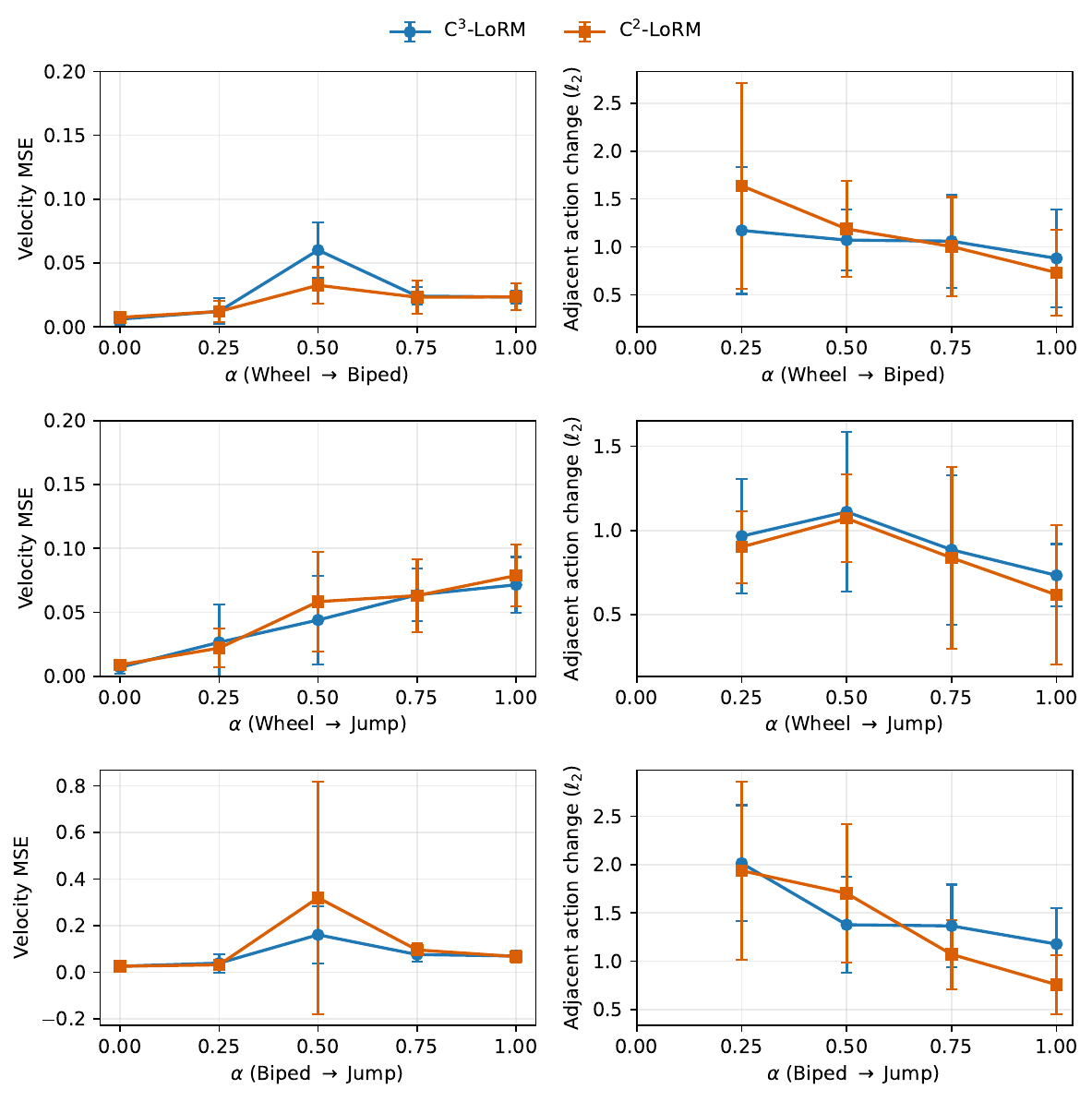}
        \vspace{-4mm}
    \caption{Pairwise interpolation between Wheel, Biped, and Jump embeddings. Left: velocity-tracking MSE. Right: action changes between adjacent interpolation points at a fixed observation. Points and error bars denote the mean and sample standard deviation across five training seeds.}
    \label{fig:latent_interpolation}
\end{figure*}

\begin{figure}[t]
    \centering
    \includegraphics[width=\columnwidth]{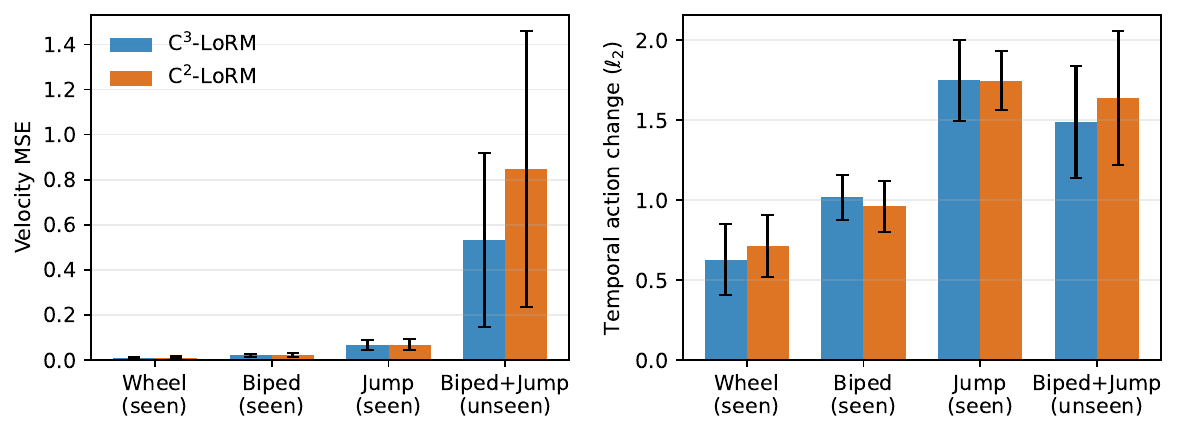}
        \vspace{-6mm}
    \caption{Velocity-tracking MSE and temporal action change under three seen commands and the unseen simultaneous Biped+Jump command.}
    \label{fig:unseen_command}
\end{figure}

  Because the endpoint embeddings also depend on the continuous command values, evaluating only one
  velocity and height could make the result dependent on a particular operating point. We therefore
  repeat the interpolation over a common $16\times8$ uniform command grid, with $v_x\in[0.2,1.0]$ m/s
  and $h\in[0.65,0.80]$ m; lateral velocity and yaw-rate commands are set to zero. At each grid
  point, the continuous command values are held fixed while only the skill embedding is interpolated.
  Over a rollout horizon of $T$ steps, the velocity-tracking error is measured by
  \begin{equation}
  E_v(\alpha)=\frac{1}{T}\sum_t\|v_t-v^{\rm cmd}\|_2^2,
  \end{equation}
  This metric is reported as ``Velocity MSE'' in the left column of
  Fig.~\ref{fig:latent_interpolation} and the left panel of Fig.~\ref{fig:unseen_command}. The
  action-path length is calculated at the same observation $o$ as $L_a=\sum_k\|
  \pi(o,z(\alpha_{k+1}))-\pi(o,z(\alpha_k))\|_2$, which measures the change in policy output along
  each interpolation path. The adjacent action changes constituting $L_a$ are reported in the right
  column of Fig.~\ref{fig:latent_interpolation}.

  For the closed-loop command evaluation, the temporal action change is measured by $
  \Delta_a=\frac{1}{T-1}\sum_{t=2}^{T}\|\mathbf{a}_t-\mathbf{a}_{t-1}\|_2$, where $\mathbf{a}_t$
  denotes the policy action at time step $t$. This metric is reported in the right panel of
  Fig.~\ref{fig:unseen_command}. Unlike $L_a$, which measures action changes along the latent
  interpolation path at the same observation, $\Delta_a$ measures action changes across consecutive
  control steps. All interpolated inputs are used only during evaluation and are not included in
  training.

  As can be seen in Fig.~\ref{fig:latent_interpolation}, averaged over the internal points of
  all three interpolation paths, Barlow Twins reduces the velocity MSE from $0.0731\pm0.0561$ to
  $0.0562\pm0.0186$, corresponding to a 23.2\% improvement over the non-contrastive variant. The
  lower mean error and cross-seed variation indicate more consistent velocity tracking during
  transitions between learned skills. To evaluate an unseen command combination, we activate Biped
  and Jump simultaneously, a combination excluded from training. As can be seen in
  Fig.~\ref{fig:unseen_command}, C$^3$-LoRM reduces the velocity MSE from $0.954\pm0.765$ to
  $0.588\pm0.480$ and the temporal action change from $1.709\pm0.524$ to $1.490\pm0.380$. These
  results show that contrastive regularization improves both inter-skill interpolation and robustness
  to unseen command combinations.

 \section{CONCLUSION}
This paper presented C$^3$-LoRM, a compact single-policy framework for multi-skill locomotion of balancing wheel-legged robots. It uses jointly trained command-conditioned low-rank modulation and Barlow-Twins regularization to distinguish locomotion skills in a latent space. This design avoids the parameter redundancy in MoE policies while achieving rolling, bipedal walking, jumping, base-height tracking, and uneven-terrain traversal. Extensions to fall recovery and $20\,\mathrm{rad/s}$ high-speed in-place spinning further demonstrate a seven-skill repertoire.

  Across the five-seed evaluation, C$^3$-LoRM achieves the highest overall reward and strong multi-terrain performance while using fewer parameters than the four-expert MoE-Loco baseline. The latent-space analysis further demonstrates clearer skill separation and improved tracking under skill interpolation and unseen command combinations. Together with the real-robot experiments, these results show that C$^3$-LoRM provides a compact and effective framework for integrating heterogeneous locomotion skills into a unified policy.

  \bibliographystyle{IEEEtran}
  \bibliography{manuscript_src/refs}
\end{document}